\documentclass[10pt,twocolumn,letterpaper]{article}

\usepackage[pagenumbers]{iccv} 

\definecolor{iccvblue}{rgb}{0.21,0.49,0.74}
\usepackage[breaklinks,colorlinks,allcolors=iccvblue]{hyperref}

\def\paperID{4919} 
\def\confName{ICCV}
\def\confYear{2025}

\title{Animatable-PIFu: Large-scale Latent Diffusion for Animatable \\Reconstruction of Clothed Humans from a Single Image}

\author{Kennard Yanting Chan \qquad Hui En Pang\\
Nanyang Technological University
}

\begin{document}
\maketitle
\begin{abstract}

In the field of animatable reconstruction of clothed humans from a single image, we seek to predict a 3D model (i.e. shape and geometry) of a clothed human subject that is in a standardized body pose, using only a single input image of that clothed human subject, who is not photographed in the standardized body pose in that input image. Existing methods tackle this task by relying on a transformation function that maps any arbitrary body pose to the standardized body pose. This function, however, is inherently only a rough estimation and often gives inaccurate results. With our Animatable-PIFu, we propose an entirely new approach that by-passes the need for the transformation function. 

Animatable-PIFu offers a total of three new contributions. The first and primary contribution is the introduction of a re-posing latent diffusion model which, via prior knowledge extracted from billions of images, is capable of re-posing a human subject within a 2D image directly. Secondly, Animatable-PIFu proposes a novel transfer-learning-based mechanism that capitalizes on unconventional data to further enhance the re-posing latent diffusion model. Thirdly, we demonstrate an optional technique to finetune and re-purpose our re-posing latent diffusion model in order to generate UV texture maps for specific body parts. Our experiments show that Animatable-PIFu outperform current SOTA methods in animatable reconstruction of clothed humans from a single image.

\end{abstract}

\section{Introduction and Motivation}
\label{sec:Introduction}

\begin{figure}[t]
\centering
\includegraphics[width=0.49\textwidth]{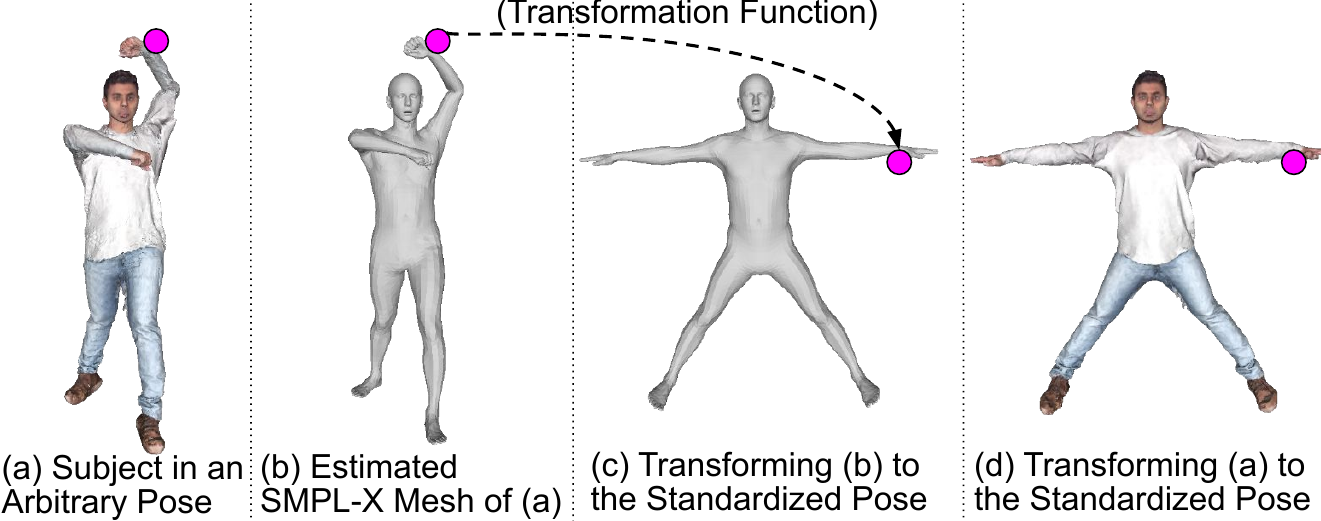}
\vspace{-6.25mm}
\caption{The transformation function maps any 3D point (e.g. the magenta point) on a clothed human body that is posed in an arbitrary body pose to its corresponding 3D position on a clothed human body in the standardized pose.}
\label{fig:FirstProblemStatement}
\vspace{-4.0mm}
\end{figure}

In the task of animatable reconstruction of clothed humans from a single image, the goal is to produce a 3D model (i.e. shape and geometry) of a clothed individual in a standardized body pose, using only one input image of that individual, who is not photographed in the standardized body pose in that input image. The standardized body pose (also called the canonical body pose) can either be the `A-pose', the `Da-pose' (used by us, shown in Fig. \ref{fig:FirstProblemStatement}c-d), or the `T-pose'. In this work, we aim to tackle \textbf{two} problems in this field. 

\textbf{Problem 1.} Firstly, to train a model that achieves the above, a dataset containing the 3D models of human subjects in the \textbf{standardized body pose} is required by current methods (e.g. ARCH \cite{huang2020arch}, ARCH++ \cite{he2021arch++}, CAR \cite{liao2023high}, etc.). However, such a dataset is currently not publicly available and limited in diversity. For example, the Cloth4D dataset \cite{zou2023cloth4d} never releases its dataset and has gone inactive. Moreover, it consists of simulated avatars rather than 3D scans of actual human subjects, and this limits its usefulness. Similarly, the MVP-Human dataset \cite{zhu2023mvp} has gone inactive without releasing its dataset. The diversity of subjects in this dataset is also limited. In addition, the RenderPeople dataset\footnote{https://renderpeople.com}, which is used by ARCH, ARCH++, and CAR, is a commercial dataset that is very costly to obtain. On the other hand, there are a greater number of readily available datasets that contain 3D models of human subjects in \textbf{non-standardized (i.e. arbitrary)} body poses. Our Animatable-PIFu addresses this dilemma by introducing a novel transfer-learning-based mechanism that demonstrates how 3D models can still be properly utilized despite having non-standardized body poses.

\begin{figure}[t]
\centering
\includegraphics[width=0.465\textwidth]{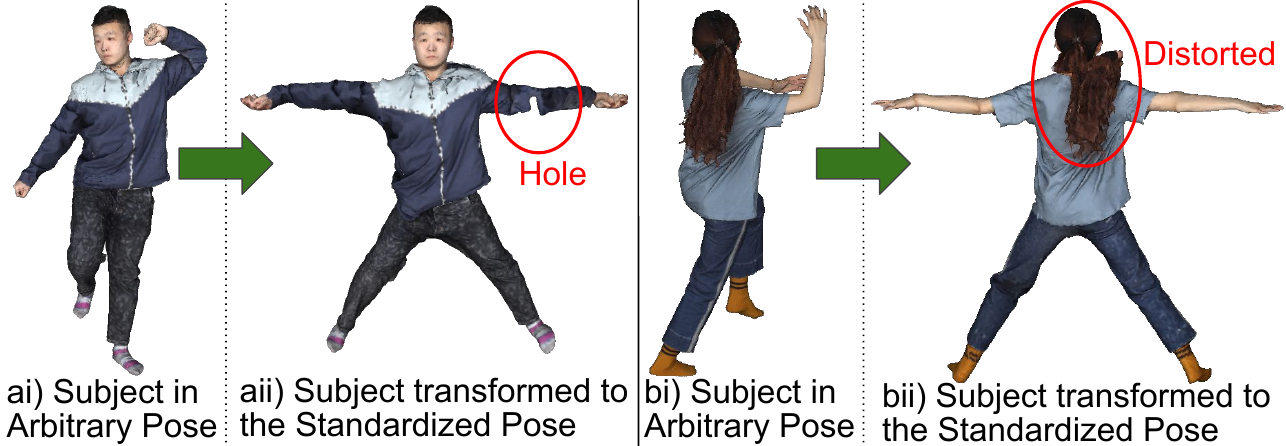}
\vspace{-3.0mm}
\caption{The transformation function (green arrow) often leads to inaccurate results.}
\label{fig:SecondProblemStatement}
\vspace{-6.0mm}
\end{figure}

\begin{figure*}[t]
\centering
\includegraphics[width=0.995\textwidth]{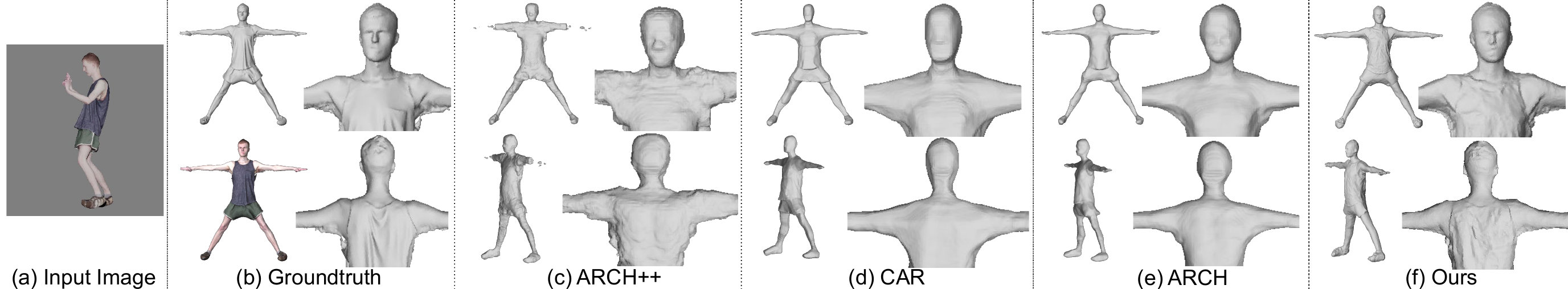}
\vspace{-3.0mm}
\caption{Our Animatable-PIFu (rightmost) compared with SOTA models}
\label{fig:SOTAPage1}
\vspace{-5.5mm}
\end{figure*}

\begin{figure}[t]
\centering
\includegraphics[width=0.475\textwidth]{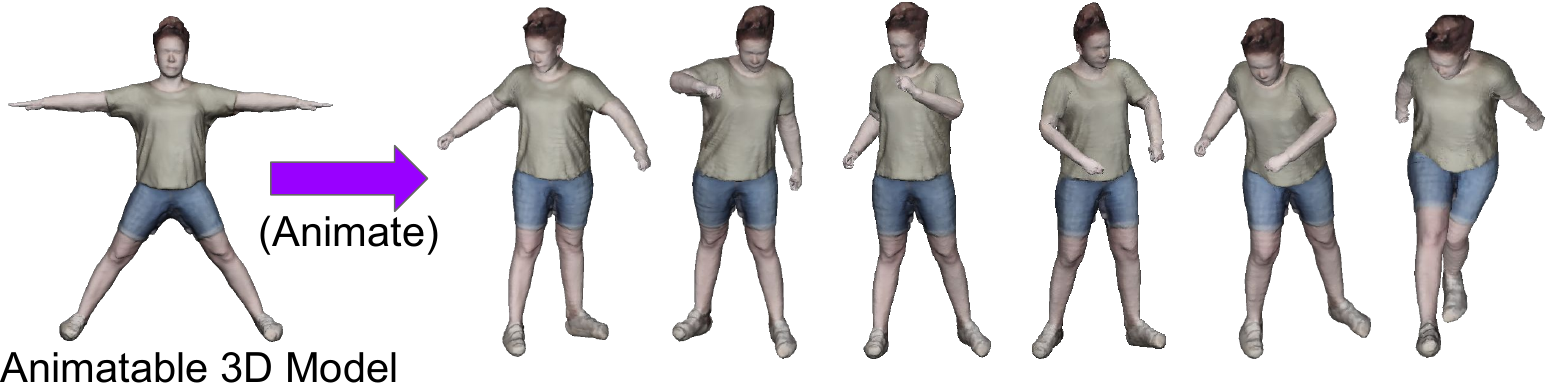}
\vspace{-7.0mm}
\caption{Animating one of our predicted 3D models.}
\label{fig:AnimationDiagram}
\vspace{-6.0mm}
\end{figure}

\textbf{Problem 2.} Secondly, existing methods in this field rely on a transformation function that maps any arbitrary body pose to the standardized body pose\footnote{Some methods do the inverse, but our arguments remain valid.}. Specifically, this function maps any 3D point on a clothed human body that is posed in an arbitrary body pose to its rightful 3D position on a clothed human body in the standardized pose (see Fig. \ref{fig:FirstProblemStatement}). The function works by relying on an underlying SMPL-X mesh \cite{SMPL-X:2019}, which is a clothless and hairless simplified model of a human body (see Fig. \ref{fig:FirstProblemStatement}b-c). However, as the SMPL-X mesh is only a clothless and hairless representation, there are points (e.g. hair or clothes) on the clothed human body (Fig. \ref{fig:FirstProblemStatement}a) that are not present on the SMPL-X mesh (Fig. \ref{fig:FirstProblemStatement}b). To map such points from an arbitrary pose to the standardized pose, the transformation function will have to use a rough heuristic, which often leads to inaccurate results as shown in Fig. \ref{fig:SecondProblemStatement}. With our Animatable-PIFu, we propose an entirely new approach that completely by-passes the need for the transformation function.

All in all, our Animatable-PIFu makes three contributions. The first and primary contribution is the introduction of a re-posing latent diffusion model. This diffusion model, which is pre-trained with billions of Internet images, has the capability to manipulate an input image of a human subject in any arbitrary pose and outputs a new image of the same human subject in the standardized pose. This enables us to completely by-pass the use of the inconsistent transformation function. This diffusion model solves \textbf{Problem 2} above. The second contribution of our Animatable-PIFu is a novel transfer-learning-based mechanism. This mechanism allows 3D models of human subjects in non-standardized or arbitrary body poses to be used as proper training data. This solves \textbf{Problem 1} above. Lastly, our third contribution is an optional technique to finetune and re-purpose our re-posing latent diffusion model so as to generate UV texture maps for specific body parts. The importance of this is explained later.

\section{Related Works}

\subsection{Reconstruction of Clothed Humans from a Single Image}

Reconstruction of clothed humans from a single image refers to the task of extracting a 3D model (e.g. mesh) of a clothed human body from a single image of a person. An important category of deep learning techniques known for consistently achieving state-of-the-art results in this field is the pixel-aligned implicit models (e.g. PaMIR \cite{zheng2021pamir}, ICON \cite{xiu2022icon}, and ECON \cite{xiu2023econ}). During training, these models learn an implicit function that represents the enclosed surface of a clothed human body. At test time, the learned implicit function is sampled using a 3D grid of evenly-spaced sample points. At each sample point, the implicit function returns an occupancy label. The occupancy label indicates whether the sample point is deemed to be `inside' or `outside' of a clothed human body's surface. Once a 3D grid of occupancy labels is obtained, a mesh resembling a clothed human body can be extracted from this grid by using the Marching Cubes algorithm \cite{lorensen1987marching}. Many works have since improved pixel-aligned implicit models, for example by integrating depth and human parsing information (IntegratedPIFu \cite{chan2022integratedpifu}), incorporating parametric human models (S-PIFu \cite{chans}), introducing better sampling schemes during training \cite{chan2024fine}, leveraging latent diffusion models (R-Cyclic Diffuser \cite{chan2024r}), and improving robustness to occlusions in the input image (Robust-PIFu \cite{chan2025robust}). Pixel-aligned implicit models have also been extended to sparse-view inputs (e.g. 3DFG-PIFu \cite{chan20243dfg}). Typically, pixel-aligned implicit models and other models in this field will output a 3D model of a clothed human subject that is in the same body pose as what is shown in the given input image. These 3D models have limited usefulness as they are usually not animatable due to self-intersections (e.g. the human subject's hand touches his/her body).

 \subsection{Animatable Reconstruction of Clothed Humans}
In contrast, in animatable reconstruction of clothed humans, we seek to generate a 3D model of a clothed human body that is posed in a standardized body pose (see Fig. \ref{fig:FirstProblemStatement}c-d), regardless of what input has been given. A 3D model in a standardized pose has no self-intersection and is animatable (see Fig. \ref{fig:AnimationDiagram}). Similarly, the top-performing class of methods in this field is the pixel-aligned implicit models (e.g. ARCH \cite{huang2020arch}, ARCH++ \cite{he2021arch++}, and CAR \cite{liao2023high}). These models uses a single image of a human subject in any body pose as input and output a 3D model (i.e. a mesh) of that human subject in the standardized pose. As explained in Section \ref{sec:Introduction} (Problem 2), these models work by using a transformation function that maps a 3D point in an arbitrary pose to a 3D point in the standardized pose (as shown in Fig. \ref{fig:FirstProblemStatement}). These models use the transformation function to re-align features that are extracted from the input image. The re-aligned features, together with a SMPL-X mesh in the standardized pose, are then used to produce a 3D model of the human subject in standardized pose. 

As a side note, there are also other models, such as \cite{li2024animatable}, \cite{hu2024gaussianavatar}, and \cite{kocabas2024hugs}, that generate a 3D model of a human subject in the standardized pose too. But these models require inputs like multiple images or videos to generate their output. In our work, we focus only on models that use a single image as input.

\section{Method}

\begin{figure*}[t]
\centering
\includegraphics[width=0.95\textwidth]{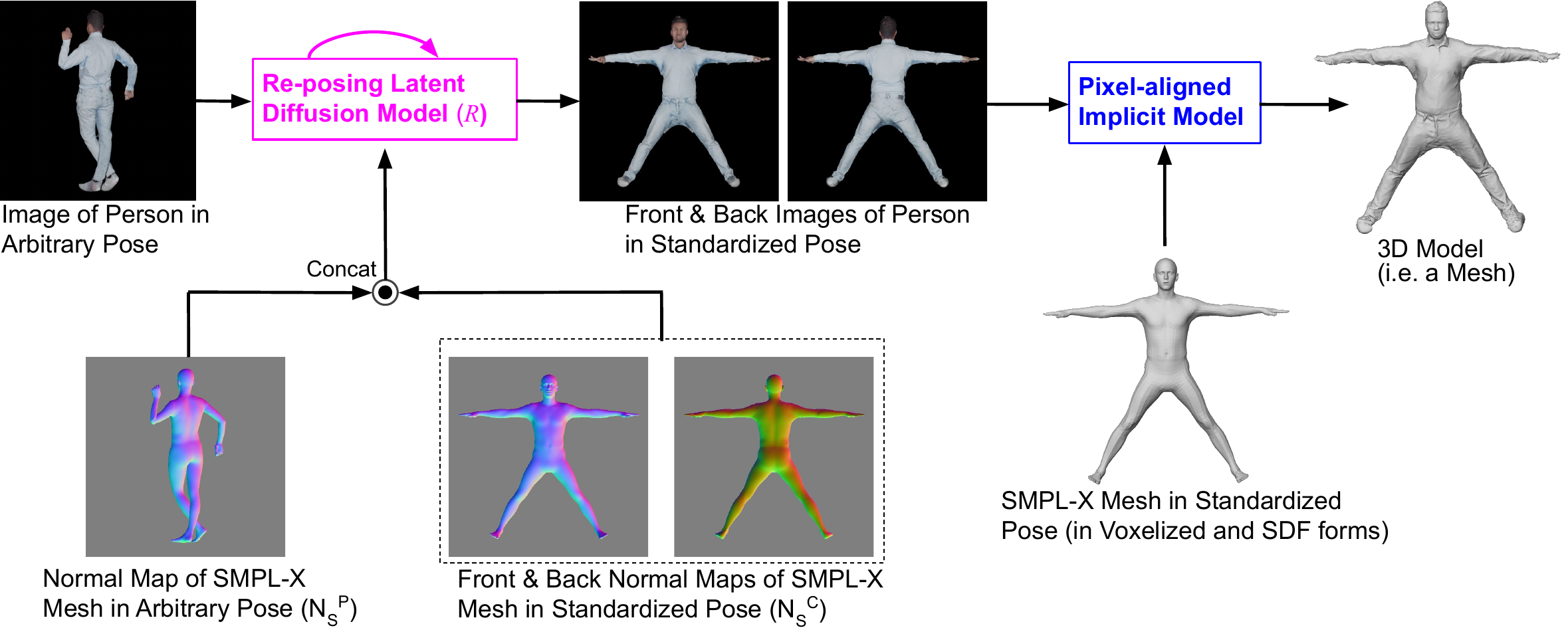}
\vspace{-2.5mm}
\caption{Overview of our Animatable-PIFu}
\label{fig:MethodDiagram}
\vspace{-6.0mm}
\end{figure*}

Our Animatable-PIFu consists of a latent diffusion model and a pixel-aligned implicit model, as shown in Fig. \ref{fig:MethodDiagram}. The latent diffusion model, called \textbf{Re-posing Latent Diffusion model} or $R$, is pretrained with billions of Internet images as done in Zero-1-to-3 \cite{liu2023zero}. We then modify and re-purpose $R$ such that it takes in an input image of a person in any arbitrary body pose and returns an output image of that person in the standardized body pose. The input image can also be taken from any arbitrary camera angle. 

If a SMPL-X mesh of the person in the input image is not given, then this SMPL-X mesh can be predicted from the input image using techniques like SMPLify-X \cite{pavlakos2019expressive}. This SMPL-X mesh, which takes the arbitrary body pose of the human subject in the input image, can be easily re-posed to the standardized body pose (as seen in Fig. \ref{fig:FirstProblemStatement}b-c). Hence, it is easy to extract the normal maps of the SMPL-X mesh in \textbf{both} the arbitrary pose and the standardized pose (i.e. the $N_S^P$ and $N_S^C$ in Fig. \ref{fig:MethodDiagram}).

Using the input image, $N_S^P$, and $N_S^C$ as inputs, our $R$ will output the front and back images of the human subject in the standardized body pose. These output images, together with the given or predicted SMPL-X mesh (that is re-posed to the standardized pose), are then used by a pixel-aligned implicit model to produce a 3D model of the human subject. Post-processing (i.e. refinement) of the 3D model is then done using a differential optimizer, as is done in ICON \cite{xiu2022icon}.

These steps will be explained more in the next section. Now, we will elaborate on the three contributions of our Animatable-PIFu: 
\begin{itemize}
\item[1.] Re-posing Latent Diffusion Model (Section \ref{sec:Re-posing}) 
\item[2.] Transfer-Learning-based Mechanism (Section \ref{sec:TransferLearning}) 
\item[3.] Re-purposed UV Texture Map Generation (Section \ref{sec:UVTexture})
\end{itemize}

\section{Re-posing Latent Diffusion Model ($R$)}
\label{sec:Re-posing}

\begin{figure}[b!]
\vspace{-4.5mm}
\centering
\includegraphics[width=0.5\textwidth]{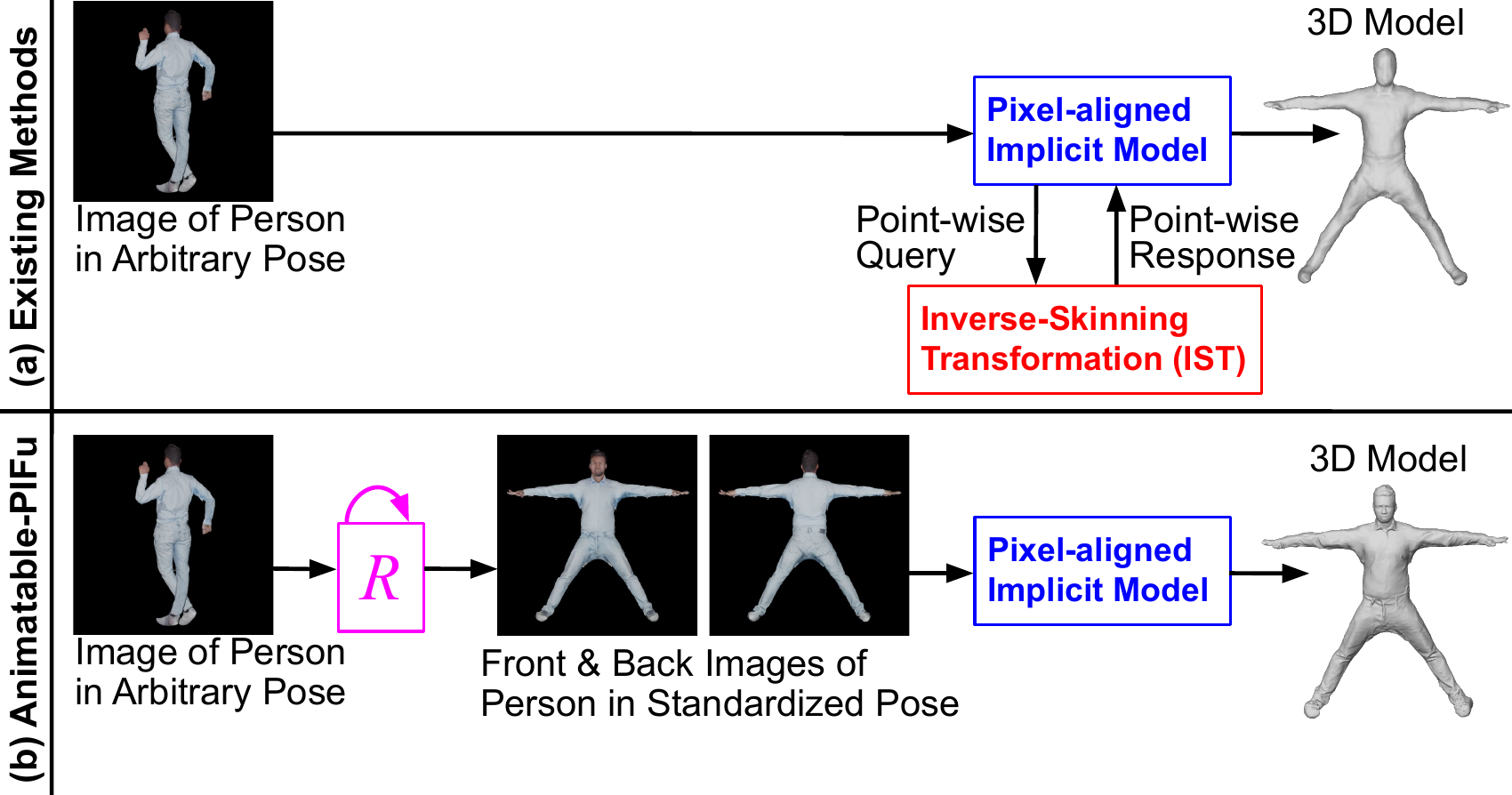}
\vspace{-7mm}
\caption{The Existing Methods vs our AnimatablePIFu.}
\label{fig:Comparison_w_ExistingMethods}
\vspace{-4.0mm}
\end{figure}

In \textbf{Problem 2} of Section \ref{sec:Introduction}, we explained an important shortcoming of existing methods. Specifically, we describe how existing methods over-rely on a transformation function that maps any 3D point on a clothed human body that is posed in an arbitrary body pose to its corresponding position on a clothed human body in the standardized body pose. This transformation function is formally known as the Inverse-Skinning Transformation (\textbf{IST}), as defined in ARCH \cite{huang2020arch} and detailed in our Supp. Mat.

IST, in turn, depends on the inverse form of the Linear Blend Skinning (\textbf{Inverse LBS}) operation defined in \cite{loper2015smpl}. 

Inverse LBS is the same as IST except that Inverse LBS transforms a SMPL-X mesh, instead of a clothed human body, from an arbitrary pose to the standardized pose. 

While Inverse LBS is an error-free operation, IST, as described in \textbf{Problem 2}, is not and will result in errors seen in Fig. \ref{fig:SecondProblemStatement}. However, existing methods, such as ARCH, ARCH++, and CAR, depend heavily on IST to work, resulting in their inconsistent performance.

Hence, a new approach that does not involve IST is needed. The reason why IST is used in existing models is to conduct re-posing operations (i.e. re-pose 3D points from an arbitrary pose to the standardized pose). We need a new way to do the re-posing operations without using IST.

Recently, Zero-1-to-3 \cite{liu2023zero} demonstrated that a latent diffusion model, which has been pre-trained on billions of images, can be manipulated and controlled such that when it is given an input image of an \textbf{object}, it will generate a novel view/image of that \textbf{object} at an arbitrary \textbf{camera viewpoint} specified by the authors.

This prompts the question of whether we can manipulate a pre-trained latent diffusion model such that when it is given an input image of a \textbf{human subject}, it generates an image of that \textbf{human subject} at any \textbf{body pose} that we specify.

This forms the motivation for our Re-posing Latent Diffusion Model ($R$), which serves to re-pose human subjects at any arbitrary pose to the standardized pose in an image. Our $R$ conducts re-posing operations in a very different manner from the aforementioned IST. As shown in Fig. \ref{fig:Comparison_w_ExistingMethods}a, existing methods directly feed the input image of a person in an arbitrary pose into a pixel-aligned implicit model, which processes the image into image features. Within the pixel-aligned implicit model, these image features are then mapped to 3D points that are re-posed from the arbitrary pose to the standardized pose\footnote{Some methods re-pose 3D points from standardized to arbitrary pose (easier to implement), but our arguments remain valid.}. To re-pose each point, the pixel-aligned implicit model uses IST, which does not always re-pose 3D points accurately, leading to errors. From a high-level perspective, the existing methods are doing both re-posing and reconstruction operations in a 3D space.

In contrast, with our $R$ (as shown in Fig. \ref{fig:Comparison_w_ExistingMethods}b), we recognise that conducting re-posing operations in a 3D space is extremely challenging. We circumvent that by instead doing the re-posing in a 2D space, which is a much simpler problem. Concretely, this means that at the start of our pipeline we will use $R$ to re-pose or manipulate an image of a person in an arbitrary pose into a new image that shows the person in the standardized pose. Once, the image has been re-posed, we can simply let the pixel-aligned implicit model do its job of 3D reconstruction without worrying about re-posing and without using the error-prone IST.

\begin{figure}[t]
\centering
\includegraphics[width=0.50\textwidth]{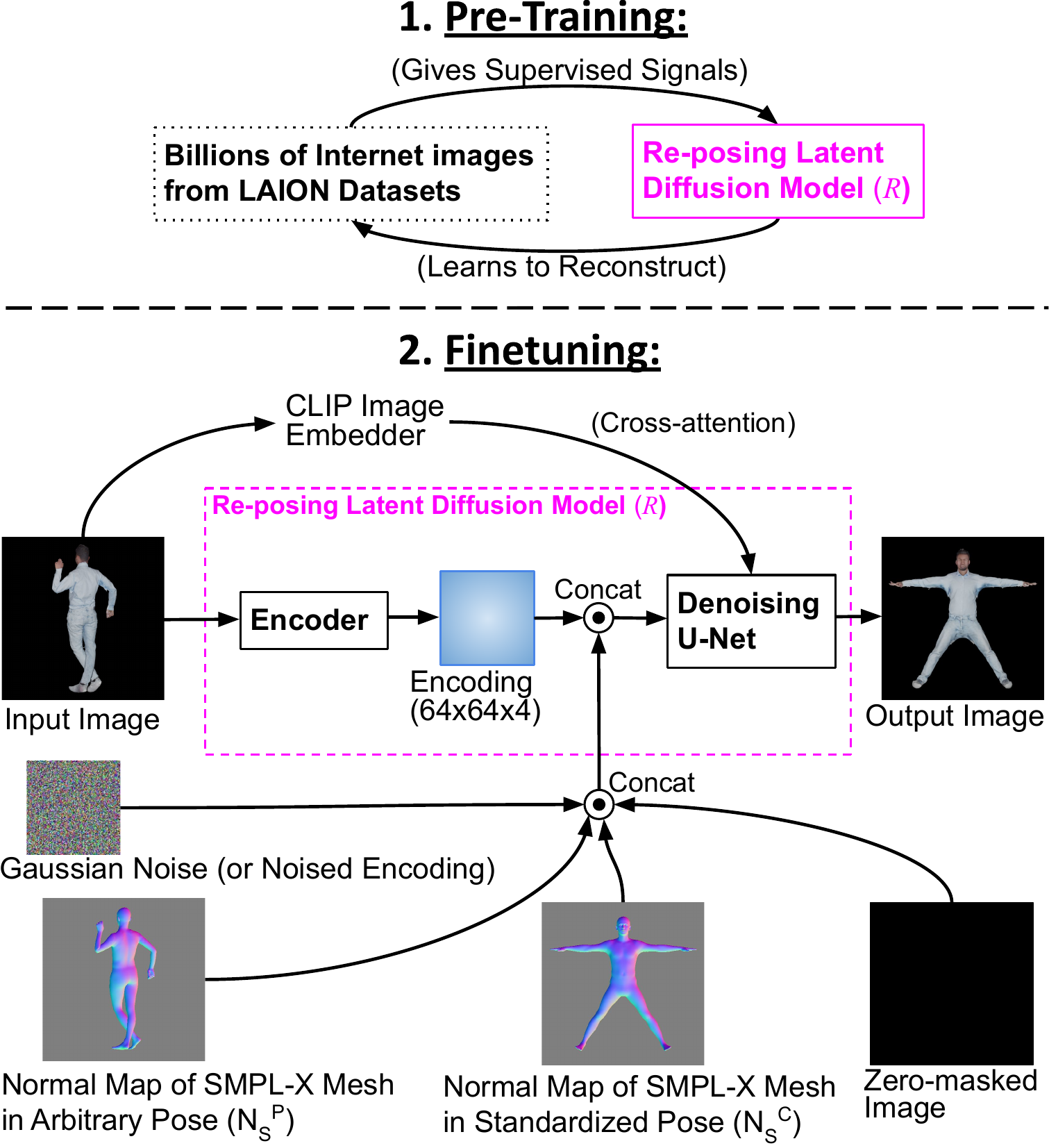}
\vspace{-7mm}
\caption{Our Re-posing Latent Diffusion Model ($R$)}
\label{fig:Detailed_MethodDiagram_RePosing_Diffuser}
\vspace{-6.0mm}
\end{figure}

Our $R$ is the primary contribution of our work, and it is also the first component to be used in our Animatable-PIFu's pipeline. A detailed outline of $R$ is shown in Fig. \ref{fig:Detailed_MethodDiagram_RePosing_Diffuser}. Like Zero-1-to-3, we start with a latent diffusion model that has been pre-trained with billions of image data from the LAION-5B and LAION aethetics v2 6+ datasets \cite{schuhmann2022laion}. Then, we re-purpose this model by fitting its Denoising U-Net with a CLIP image embedder and a cross-attention mechanism, as shown in the figure. Moreover, three additional inputs are attached to the latent diffusion model via channel concatenation: 
\begin{itemize}
\item[1.] Normal map of SMPL-X mesh in arbitrary pose ($N_S^P$) 
\item[2.] Normal map of SMPL-X mesh in standardized pose ($N_S^C$) 
\item[3.] Zero-masked image. A placeholder to be used later.
\end{itemize}

The $N_S^P$ informs the latent diffusion model of the initial, arbitrary body pose that is present in the input image. The $N_S^C$ informs the latent diffusion model to generate a new image that adopts the standardized body pose. 

The latent diffusion model, which is our $R$, will be run for two iterations. In the first iteration, it will denoise the randomly generated Gaussian noise and output a front image that portrays the human subject in the standardized body pose. In the second iteration, the newly generated front image will replace the zero-masked image, and $N_S^C$ will be replaced by a normal map of the SMPL-X mesh in standardized pose \textbf{viewed from the back}. At the end of the second iteration, $R$ will output a back image that portrays the human subject in the standardized pose. In total, $R$ will produce two images (i.e. front and back images), as shown in Fig. \ref{fig:MethodDiagram}. 

As also illustrated in Fig. \ref{fig:MethodDiagram}, these two images will be fed to our pixel-aligned implicit model, which will generate a 3D model. The pixel-aligned implicit model used by us is only a slightly modified version of the one used in PaMIR \cite{zheng2021pamir}. Thus, our pixel-aligned implicit model is not a focus of this work, and its implementation will only be described in our Supp. Mat.

\section{Transfer-Learning-based Mechanism (TBM) for Non-standardized Poses}
\label{sec:TransferLearning}

\begin{figure}[b]
\vspace{-0mm}
\centering
\includegraphics[width=0.495\textwidth]{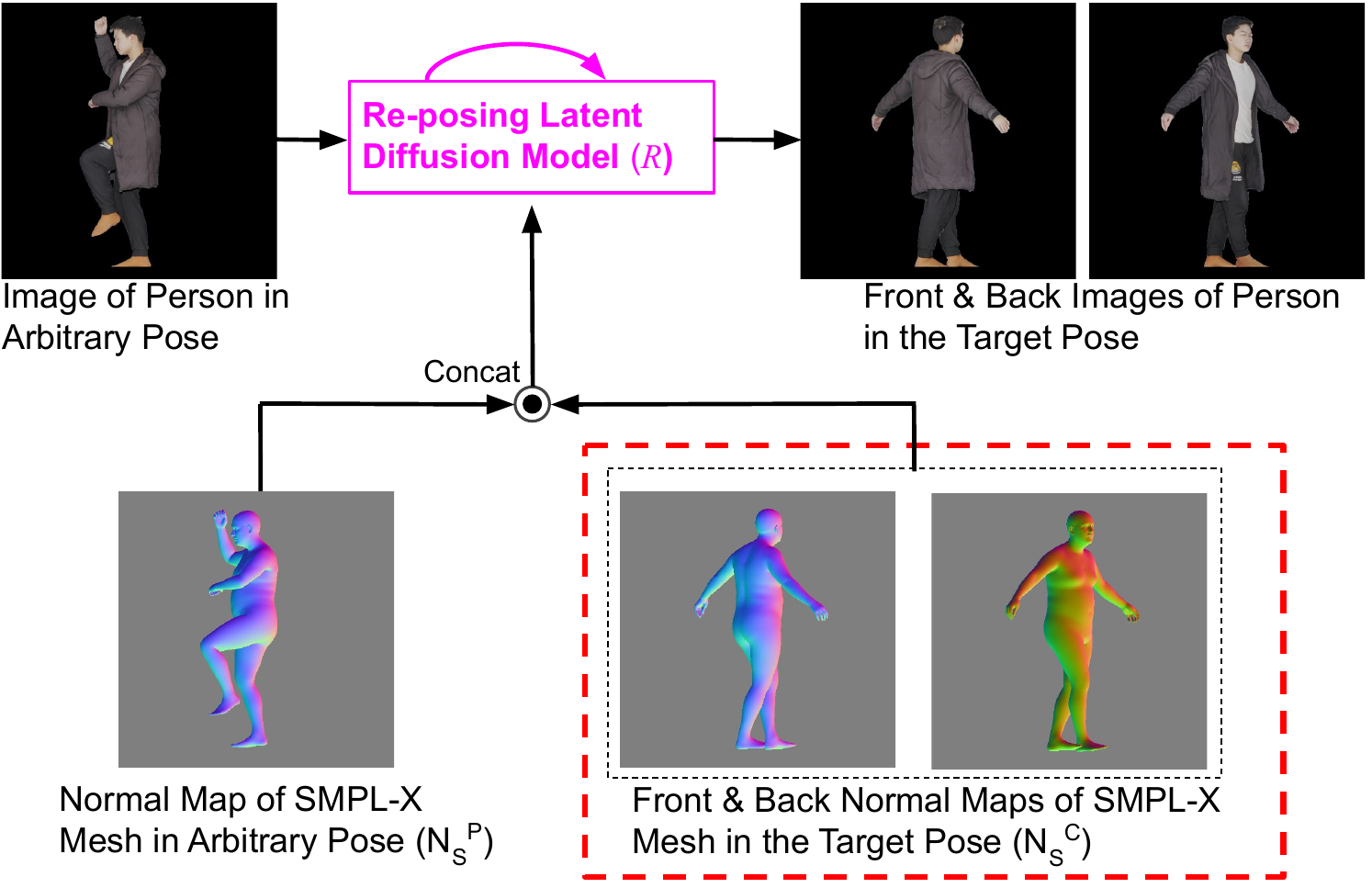}
\vspace{-7mm}
\caption{Our Transfer-Learning-based Mechanism}
\label{fig:TransferLearningMechanism}
\vspace{-5.0mm}
\end{figure}

As explained in \textbf{Problem 1} of Section \ref{sec:Introduction}, the existing methods can only be trained on 3D models of human subjects in the standardized body pose. This restricts the existing methods to a very tiny range of datasets that are largely inaccessible. To overcome this, as well as to improve diversity in training data, we propose a \textbf{transfer-learning-based mechanism (TBM)} to learn from 3D models in non-standardized poses. TBM is the second contribution of this work.

Please refer to Fig. \ref{fig:MethodDiagram}. In TBM, we relax the constraint imposed on input $N_S^C$. Specifically, we no longer compel $N_S^C$ to be the normal map of a SMPL-X mesh in the \textbf{standardized body pose}. Now, $N_S^C$ can be of any \textbf{target body pose}, and the corresponding output image generated by $R$ will be an image of the clothed human subject in the body pose specified by $N_S^C$. This is illustrated in Fig. \ref{fig:TransferLearningMechanism}. If we compare Fig. \ref{fig:MethodDiagram} with Fig. \ref{fig:TransferLearningMechanism}, we observe that the latter is a generalization of the former.

Hence, to train our $R$, we no longer require 3D models in the standardized pose. As long as we have at least two 3D models that pertain to the same clothed human subject but in different body poses, we can use TBM to train our $R$. 

In many datasets of 3D human models, such as the THuman2.0 \cite{tao2021function4d}, BUFF \cite{Zhang_2017_CVPR}, and MultiHuman \cite{zheng2021deepmulticap} datasets, while there might not be any 3D models in standardized pose, there are 3D models of the same clothed human subject in different poses. Thus, these datasets can be used in TBM to train our $R$.

In the event that we do not have 3D models of the same clothed human subject in different poses, it is actually possible for our TBM to use any 3D clothed human model to train our $R$. To do so, we set the target pose in $N_S^C$ to be the same as the arbitrary pose in the input image. But we ensure that the input image is taken from a different camera angle as the output image (e.g. input image is taken from the front, but output image is taken from the right). This means that $N_S^P$ is the same as $N_S^C$ except that these normal maps are taken from different camera angles. However, due to the lower diversity of data, using TBM in this manner is less effective than if we have 3D models of the same human subject in different poses. More details on this in our Supp. Mat.

So far, we describe how our $R$ can be trained, but our Animatable-PIFu consists of both our $R$ and a pixel-aligned implicit model. As we use a typical pixel-aligned implicit model that is similar the one used in PaMIR \cite{zheng2021pamir}, it can be trained with any 3D model, regardless of its body pose or which clothed human subject the 3D model corresponds to. 

Therefore, by using TBM, both our $R$ and pixel-aligned implicit model can be trained even if we do not have 3D models in the standardized pose. In other words, even without training on any 3D model in standardized pose, our Animatable-PIFu can still predict a 3D model in standardized pose.

In our experiments, however, we have to compare our Animatable-PIFu with existing methods, which cannot be trained if we do not use 3D models in standardized pose. In order to ensure our experiments are fair, we pre-train our Animatable-PIFu using TBM before fine-tuning with 3D models in standardized pose. Nevertheless, in our Supp. Mat., we show the performance of our Animatable-PIFu if it is only trained using TBM (i.e. zero-shot performance).

\section{Re-purposed UV Texture Map Generation}
\label{sec:UVTexture}

Our third and last contribution is our optional Re-purposed UV Texture Map Generation, which re-purposes our trained $R$ to generate UV texture maps for specific body parts.

\begin{figure}[t]
\centering
\includegraphics[width=0.495\textwidth]{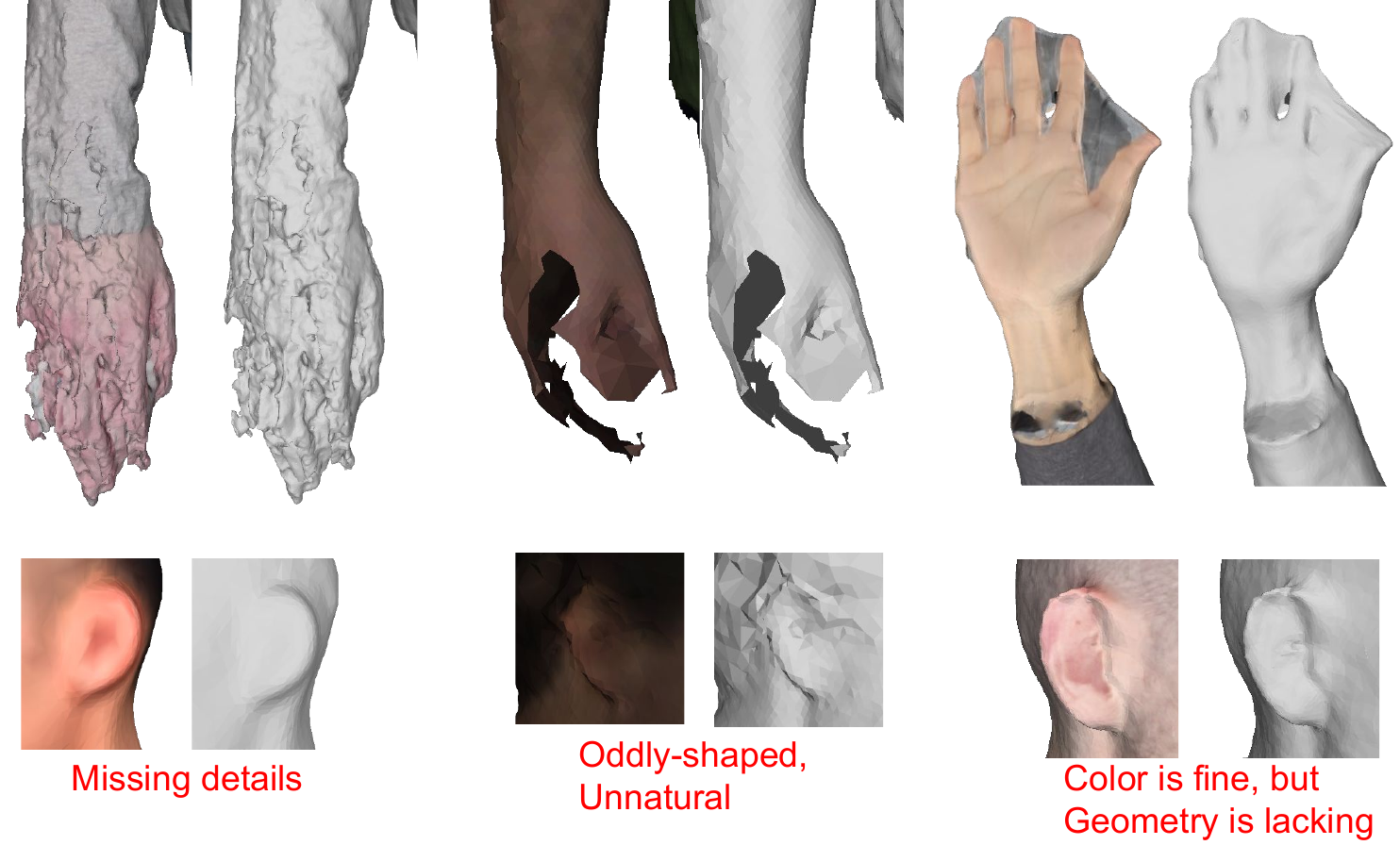}
\vspace{-7mm}
\caption{Quality Problems with Hands and Ears of 3D models from 2K2K, BUFF, THuman2.0, and SIZER datasets.}
\label{fig:Problems_w_Hands_Ears}
\vspace{-5.0mm}
\end{figure}

We observe that in many datasets of 3D human models, the hands and ears of the human subjects are often improperly captured, resulting in these body parts appearing deformed and distorted (see Fig. \ref{fig:Problems_w_Hands_Ears}). This makes it difficult for any model (including our pixel-aligned implicit model) that is trained on these datasets to learn to generate 3D models with properly shaped hands and ears. Moreover, it has been well-documented that pixel-aligned implicit models have difficulties in reconstructing delicate body parts like hands and ears \cite{xiu2023econ,chan2022integratedpifu,chan2024fine}. Thus, it may be desirable to replace the hands and ears (or other delicate body parts) of the 3D model predicted by our pixel-aligned implicit model with the hands and ears from a SMPL-X mesh, as has been done in ECON \cite{xiu2023econ}. 

\begin{figure}[b]
\centering
\includegraphics[width=0.495\textwidth]{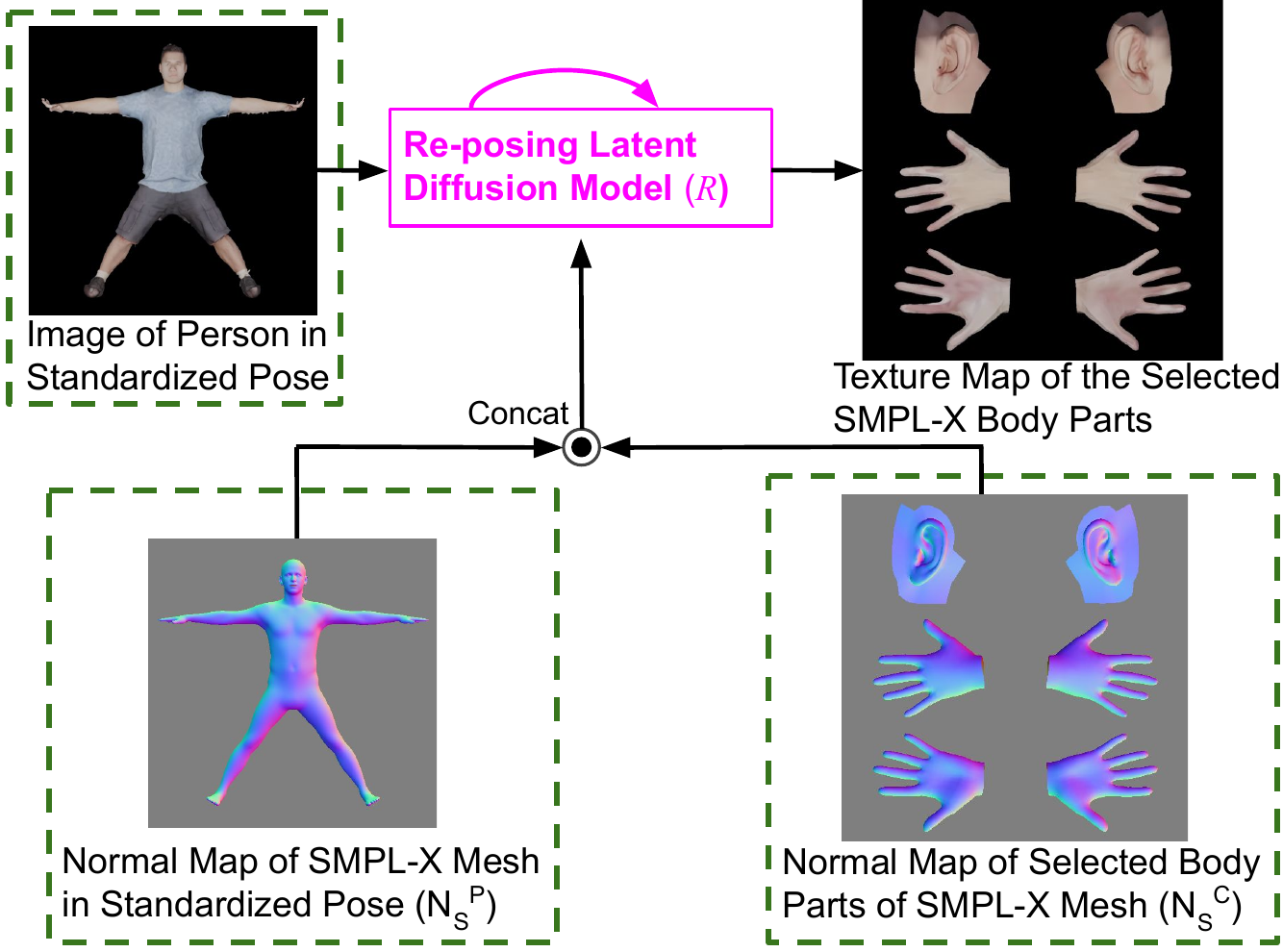}
\vspace{-7mm}
\caption{Our Re-purposed UV Texture Map Generation.}
\label{fig:RepurposedUVTextureMap}
\vspace{-5.0mm}
\end{figure}

The problem, however, is that we do not have color or texture information for the hands and ears from a SMPL-X mesh. If we refer to Fig. \ref{fig:MethodDiagram}, we see that our $R$ produces the front and back images of the human subject in the standardized pose. These images, along with straightforward color-blending operations, will allow us to fully color the 3D model produced by our pixel-aligned implicit model. But if we choose to replace the hands and ears of this 3D model with the hands and ears from a SMPL-X mesh, then the hands and ears of the updated 3D model will be uncolored. 

To resolve this, we use our Re-purposed UV Texture Map Generation. Firstly, we make a copy of our trained $R$ and then modify this copy from Fig. \ref{fig:TransferLearningMechanism} to Fig. \ref{fig:RepurposedUVTextureMap}. The changes are indicated as the green dotted boxes in Fig. \ref{fig:RepurposedUVTextureMap}. The first change is to switch $N_S^C$ from a normal map of a SMPL-X body in a target pose to a normal map of only selected body parts from the SMPL-X body. This tells the copied $R$ to produce an image (i.e. a texture map in this case) that contains the RGB values of those selected body parts. It is important to highlight that regardless of whether we look at Fig. \ref{fig:MethodDiagram}, Fig. \ref{fig:TransferLearningMechanism}, or Fig. \ref{fig:RepurposedUVTextureMap}, the function of $N_S^C$ has always remain the same: to indicate to $R$ what the required output is. This consistency is the reason why we can easily re-purpose our trained $R$ for UV texture map generation, instead of having to train a new $R$ from scratch.

The next change is to switch $N_S^P$ from a normal map of a SMPL-X body in an arbitrary pose to a normal map of a SMPL-X body in the standardized pose. Correspondingly, the input image to this copied $R$ will now be an image of a person in the standardized pose, and this image is simply the output front image produced by our original $R$ in Fig. \ref{fig:MethodDiagram}. We use the output front image as the input to our copied $R$ so that the texture map produced by the copied $R$ will be consistent with this output front image. This consistency is important as the output front image itself will be used to color the 3D model produced by our Animatable-PIFu. In our Supp. Mat., we explain in detail how we color the 3D models generated by Animatable-PIFu. Likewise, it is by deliberate design that the function of $N_S^P$, which is to indicate to $R$ what the body pose of the input image is, has been consistent in Fig. \ref{fig:MethodDiagram}, Fig. \ref{fig:TransferLearningMechanism}, and Fig. \ref{fig:RepurposedUVTextureMap}.

It is important to note that the output of this copied $R$ is a texture map of the body parts from a SMPL-X mesh, instead of the body parts from a clothed human body, unlike Fig. \ref{fig:MethodDiagram} and Fig. \ref{fig:TransferLearningMechanism}.

After modifying the copied $R$ with these changes, we finetune it with groundtruth inputs and outputs before using it for texture map generation. The generated texture maps can be UV-mapped to the SMPL-X hands and ears, thereby resulting in colored SMPL-X hands and ears. We can then replace hands and ears of our predicted 3D model with the colored SMPL-X hands and ear. The results are shown later.

\section{Experiments}

\subsection{Datasets}
In our experiments, we use the SIZER dataset \cite{tiwari20sizer} to train both our Animatable-PIFu and current SOTA methods. The SIZER dataset contain 3D human models (i.e. 3D scans) of human subjects that are in the `A-like' poses. In these poses, the 3D human models have limited self-interactions. Thus, we are able to re-pose these 3D human models to the standardized pose, which is defined as the `Da-pose' in this work. In total, we use 526 3D models from the SIZER dataset. A 80-20 train-test split of the dataset is used. 

Additionally, in order to use our Transfer-Learning-based Mechanism (TBM), we utilize the THuman2.0 dataset \cite{tao2021function4d} to pre-train our AnimatablePIFu. It is not possible to use THuman2.0 dataset to pre-train or train the current SOTA methods because 3D human models from the THuman2.0 are not in standardized pose. Also, most 3D human models from THuman2.0 have self-intersections, thus it is not feasible to re-pose these 3D human models to the standardized pose as well. 

For each 3D human model (now in `Da-pose') in the SIZER dataset, we first render the front and back images. Next, the 3D human model is re-posed to a random, arbitrary body pose. Then, we render 36 RGB images of the 3D human model at 10 degree intervals (azimuth rotation) using a weak-perspective camera. This is similar to the experimental set-up in \cite{chan2024fine}.

In addition, we also use the BUFF dataset \cite{Zhang_2017_CVPR} to evaluate the methods. To do so, we re-pose the 3D human models in BUFF dataset to the standardized pose. None of the models is trained using the BUFF dataset. Lastly, we manually inspect the 3D human models in the THuman2.0 dataset and select those 3D human models with limited self-intersections. The number of such 3D human models are insufficient for training or pre-training but is adequate for evaluation. Thus, we re-pose them to the standardized pose and use them to evaluate the our Animtable-PIFu and current SOTA methods.  

The datasets are prepared before any of the methods is trained so as to ensure fair comparison between the methods. All methods are given the groundtruth SMPL-X meshes.

\begin{figure}[b]
\centering
\includegraphics[width=0.45\textwidth]{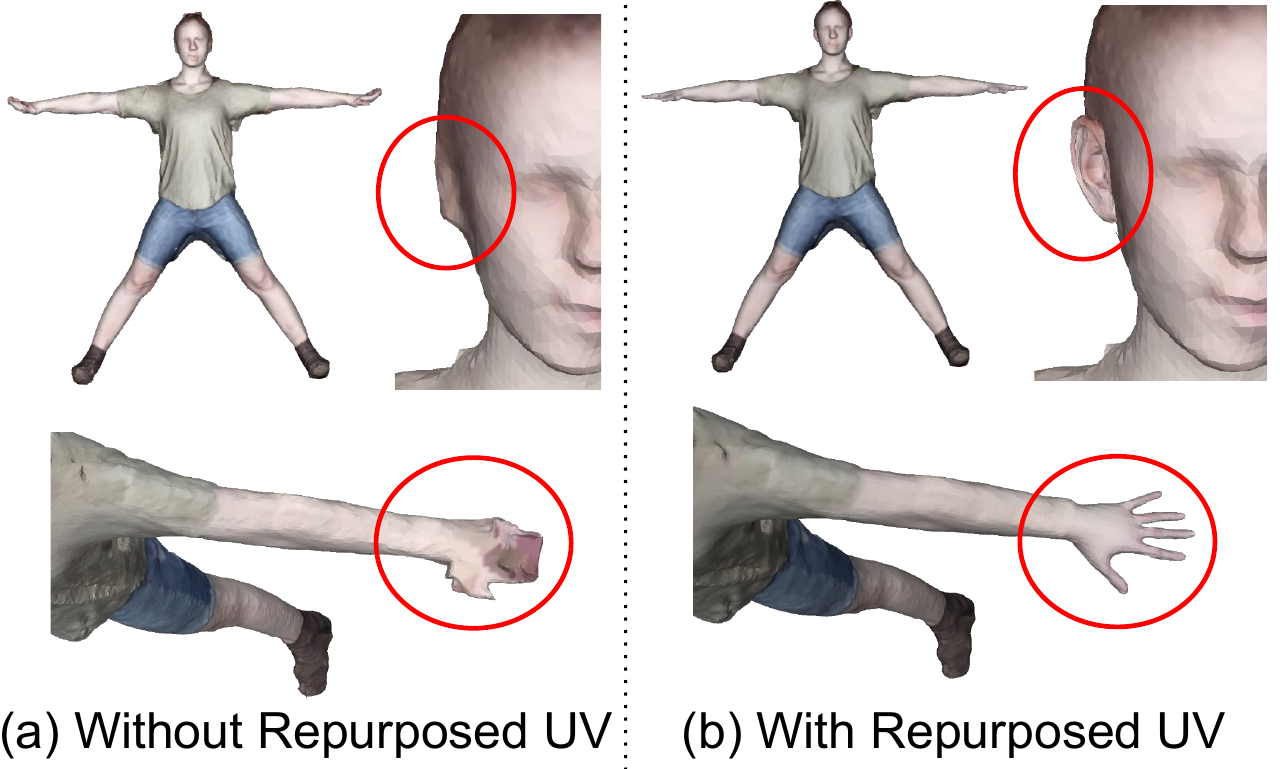}
\vspace{-2mm}
\caption{Without vs With Re-purposed UV Texture Map}
\label{fig:Ablation_Repurposed_UV_Maps}
\vspace{-6.0mm}
\end{figure}

\begin{figure*}[t]
\centering
\includegraphics[width=0.95\textwidth]{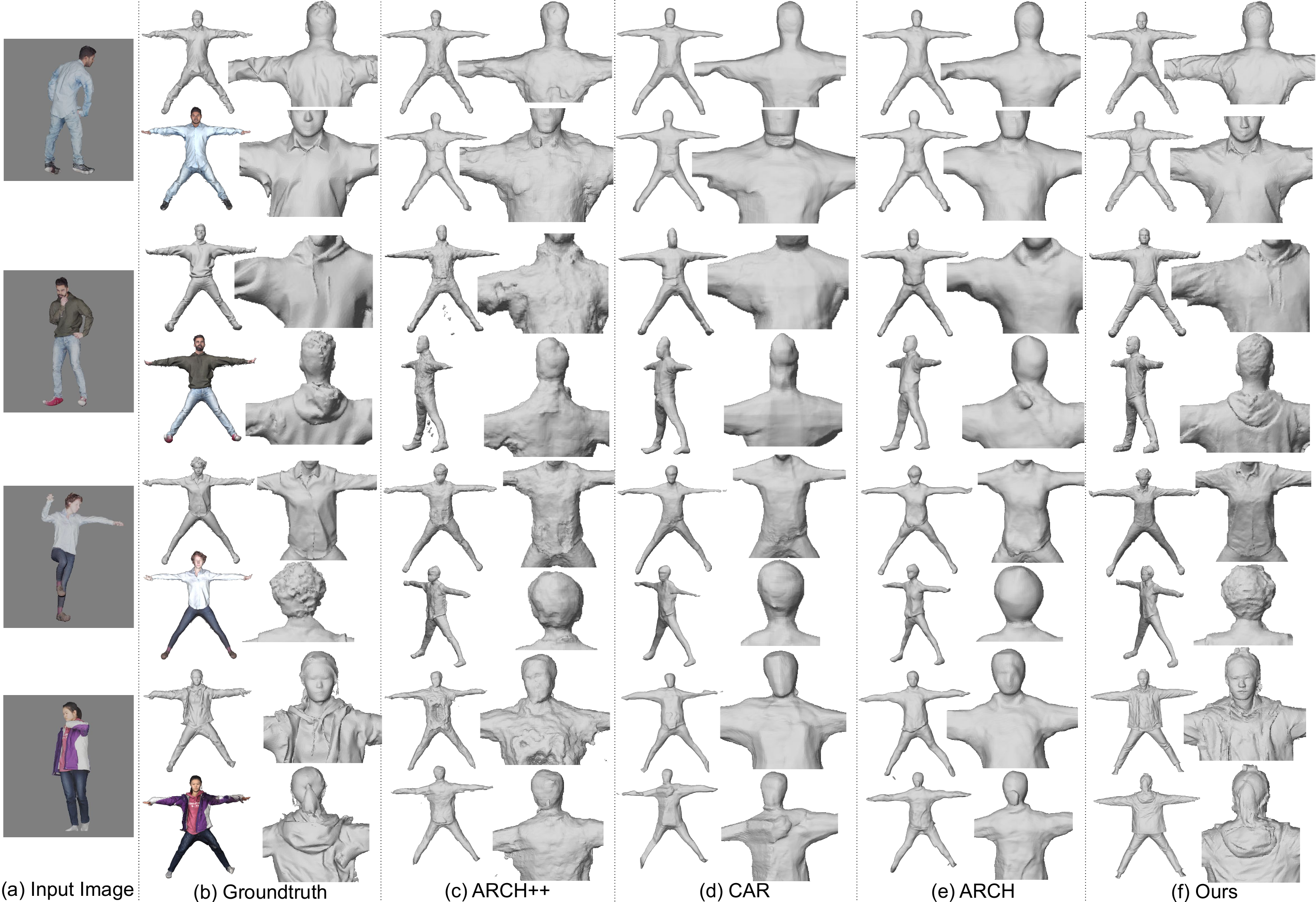}
\vspace{-2.5mm}
\caption{Qualitative Evaluation with SOTA methods}
\label{fig:SOTAPage2}
\vspace{-3.5mm}
\end{figure*}

\begin{figure*}[h!]
\centering
\includegraphics[width=0.75\textwidth]{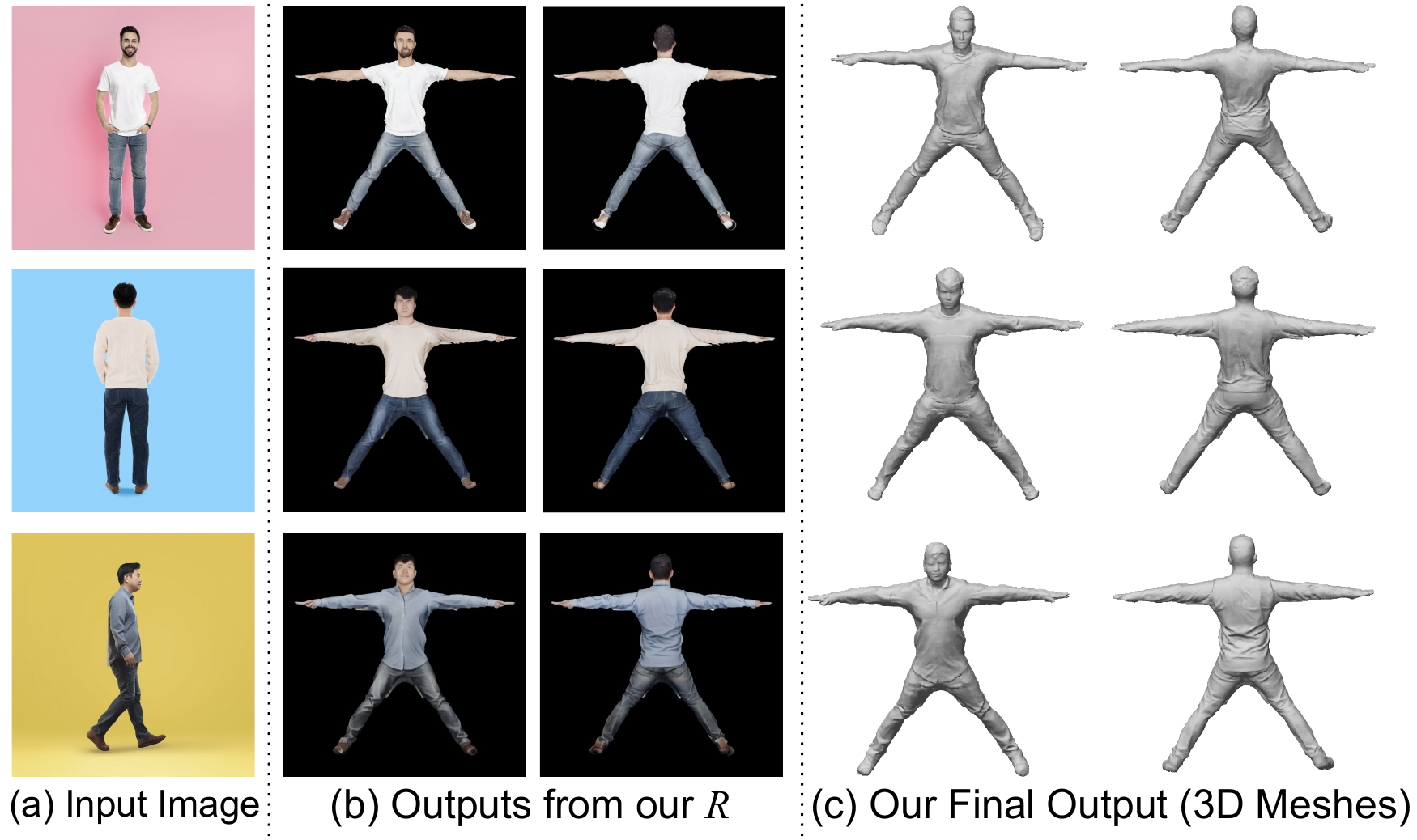}
\vspace{-3.0mm}
\caption{Results on real, Internet images sourced from Adobe Stock.}
\label{fig:ShortenedInternetPhotos}
\vspace{-1.0mm}
\end{figure*}

\vspace{-2.5mm}
\setlength{\tabcolsep}{4pt}
\begin{table}[t]
\begin{center}
\caption{Quantitative Evaluation with SOTA methods. \\(*) - To be fair to the SOTA models, when we evaluate our model on THuman2.0, we use a version of our model that is not pre-trained or trained on any THuman2.0 data.}
\vspace{-3.5mm}
\label{table:sota}
\resizebox{0.995\columnwidth}{!} {
\begin{tabular}{l|ll|ll|ll}
\hline 
 & \multicolumn{2}{c|}{SIZER} & \multicolumn{2}{c}{BUFF} & \multicolumn{2}{c}{THuman2.0} \\
Methods & CD (10\textsuperscript{-5}) & P2S (10\textsuperscript{-5}) & CD (10\textsuperscript{-5}) & P2S (10\textsuperscript{-5}) & CD (10\textsuperscript{-4}) & P2S (10\textsuperscript{-4}) \\
\hline
ARCH & 11.80 & 13.64 & 8.175 & 6.851 & 2.542 & 2.234  \\ 
ARCH++ & 15.34 & 16.60 & 19.07 & 27.74 & 3.431 & 3.954  \\ 
CAR & 12.47 & 10.10 & 14.04 & 12.18 & 4.832 & 3.595  \\ 
Ours & {\bf 8.360} & {\bf 8.804} & {\bf 6.045} & {\bf 6.013} & {\bf 2.057*} & {\bf 2.119*}  \\
\hline
\end{tabular} 
}
\end{center}
\vspace{-6.5mm}
\end{table}
\setlength{\tabcolsep}{1.4pt}

\subsection{Comparison with State-of-the-art}

We compare our Animatable-PIFu against current SOTA methods on animatable reconstruction of clothed humans from a single image. The current methods include ARCH \cite{huang2020arch}, ARCH++ \cite{he2021arch++}, and CAR \cite{liao2023high}. 

In our quantitative evaluation, we use Chamfer Distance (CD) and Point-to-Surface (P2S) as metrics. These metrics are also used in \cite{hong2021stereopifu,cao2023sesdf,liao2023high}.

\vspace{-2mm}
\paragraph{Qualitative Evaluation}
We compare the methods qualitatively in Fig. \ref{fig:SOTAPage1}, Fig. \ref{fig:SOTAPage2}, and Fig. \ref{fig:ShortenedInternetPhotos}. In Fig. \ref{fig:SOTAPage1}, we show that, despite the challenging input image (i.e. a side view), our method is able to reconstruct a mesh with structural accuracy and precise details. In Fig. \ref{fig:SOTAPage2}, we further test our method on various types of input images, and it is clear that our Animatable-PIFu is able to deal with each scenario robustly. In Fig. \ref{fig:ShortenedInternetPhotos}, we show our results on real Internet images. See our Supp. Mat. for more results and analysis.

\vspace{-2mm}
\paragraph{Quantitative Evaluation}
In Tab. \ref{table:sota}, we compared our Animatable-PIFu with the SOTA methods quantitatively. The table shows that our Animatable-PIFu significantly outperformed the SOTA models in all three datasets.

\subsection{Ablation Studies}

\paragraph{Evaluation of our Transfer-Learning-based Mechanism (TBM)}
In Tab. \ref{table:ablation_TBM}, we see that without TBM, the performance of our Animatable-PIFu deteriorates. This makes sense as TBM enables our Animatable-PIFu to learn from the THuman2.0 dataset (contains only 3D models in non-standardized poses) and observe more diverse training data.

\setlength{\tabcolsep}{4pt}
\begin{table}[t]
\begin{center}
\caption{Ablation on Transfer-Learning-based Mechanism}
\vspace{-3.5mm}
\label{table:ablation_TBM}
\resizebox{0.60\columnwidth}{!} {
\begin{tabular}{l|ll}
\hline 
 & \multicolumn{2}{c}{BUFF} \\
Methods & CD (10\textsuperscript{-4}) & P2S (10\textsuperscript{-4}) \\
\hline
Ours without TBM & 7.089 & 6.835  \\ 
Ours & {\bf 6.045} & {\bf 6.013}  \\
\hline
\end{tabular} 
}
\end{center}
\vspace{-6.5mm}
\end{table}
\setlength{\tabcolsep}{1.4pt}

\vspace{-1.0mm}

\paragraph{Evaluation of our Re-purposed UV Texture Maps}
If we do not use our Re-purposed UV Texture Map Generation, then we have no color information for the SMPL-X hands and ears, and we cannot replace the hands and ears of our predicted 3D models with the SMPL-X hands and ears (see Fig. \ref{fig:Ablation_Repurposed_UV_Maps}a). On the other hand, with our Re-purposed UV Texture Map Generation, we can produce Fig. \ref{fig:Ablation_Repurposed_UV_Maps}b instead. See our Supp. Mat. for more of Animatable-PIFu's results on colored 3D models with replaced hands and ears.

\vspace{-1.0mm}

\paragraph{Robustness of Animatable-PIFu to Very Challenging Images}
In Supp. Mat., we demonstrate how Animatable-PIFu is also robust to very challenging input images, such as extreme camera angles, perspective distortion, and poor lightings. This is possible because our $R$ is pre-trained on billions of diverse images, giving it highly-generalizable knowledge.

\section{Conclusion}
We have introduced Animatable-PIFu, which consists of a re-posing latent diffusion model that re-poses a person within an image, a novel transfer-learning-based mechanism that learns from 3D human models in non-standardized poses, and a re-purposed UV texture map generation.

\newpage

{
    \small
    \bibliographystyle{ieeenat_fullname}
    \bibliography{main}
}

\end{document}